\documentclass[10pt,twocolumn,letterpaper]{article}

\usepackage[pagenumbers]{cvpr} 

\usepackage{balance}

\usepackage{multicol}

\definecolor{cvprblue}{rgb}{0.21,0.49,0.74}
\usepackage[pagebackref,breaklinks,colorlinks,allcolors=cvprblue]{hyperref}

\def\confName{CVPR}
\def\confYear{2027}
\title{Inside the Maze: Explicit Planning Costs for Navigation Latent World Models}

\author{
Liuyang~Bai \quad Xinhao~Liu \quad Jing~Zhang \quad Chen~Feng\\[2pt]
New York University\\
{\ttfamily\small \url{https://ai4ce.github.io/NavLWM/}}
}

\makeatletter
\apptocmd{\@maketitle}{%
    \noindent\begin{minipage}{\textwidth}
        \captionsetup{type=figure}
        \centering
        \includegraphics[width=\linewidth]{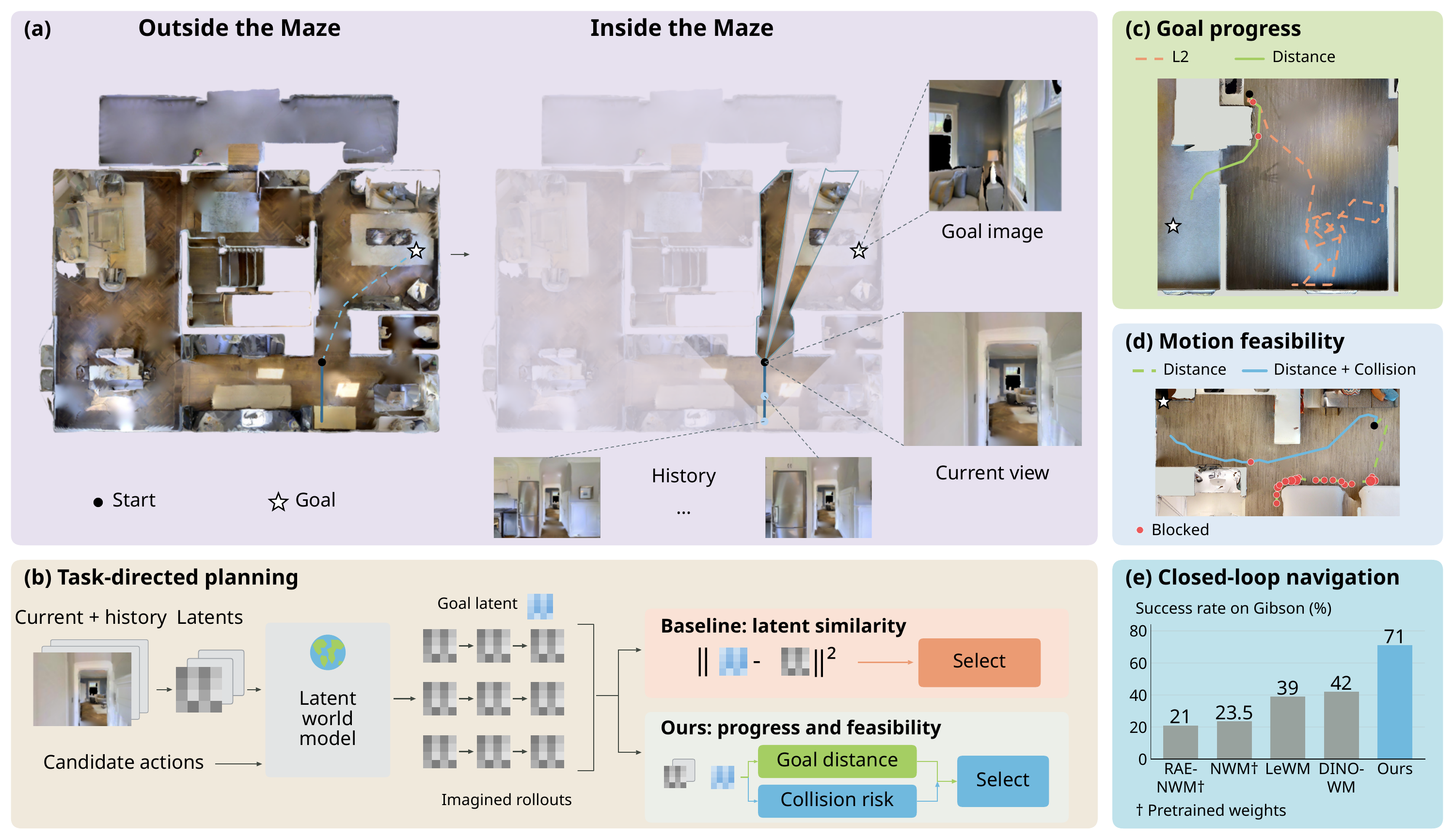}
        \caption{\textbf{Explicit navigation costs for planning inside the maze.}
        (a) A full view exposes scene connectivity, while an agent for navigation tasks receives only local first-person observations and their history.
        (b) Our model evaluates candidate latent rollouts by explicitly learned goal distance and collision risk.
        (c) Distance-guided planning supports progress across spaces.
        (d) Collision-aware planning reduces blocked forward motion.
        (e) Overall closed-loop navigation success rates on Gibson compared to World Model baselines.
        }
        \label{fig:motivation}
    \end{minipage}\par
    \vspace{1em}
    \noindent\begin{minipage}{\textwidth}
        \normalsize
        \renewenvironment{abstract}{%
            \noindent\makebox[\dimexpr(\linewidth-\columnsep)/2\relax][c]{\large\bfseries Abstract}\par\vspace{8pt}\itshape
        }{\par}
        
\begin{abstract}
\setlength{\multicolsep}{0pt}
\setlength{\parindent}{0pt}
\begin{multicols}{2}
Latent world models support visual planning by predicting and evaluating
the consequences of candidate actions.
In partially observed image-goal navigation, short imagined rollouts
often end at intermediate viewpoints, whose latent similarity to the
goal can misrepresent progress along the remaining route.
We introduce NavLWM, a task-directed latent world model with a
joint-embedding predictive architecture (JEPA).
It jointly learns visual dynamics, remaining geodesic distance, and
blocked-motion risk, and uses these costs to evaluate imagined
action sequences.
\par\columnbreak
On 200 Gibson episodes, learning and planning with explicit distance costs increases arrival success from 40.5\% to 62.5\%.
Incorporating blocked-motion prediction and its corresponding planning cost further raises success to 71.0\% and reduces the blocked-action rate from 35.4\% to 17.8\%.
Training and planning ablations further show benefits from jointly learning these costs with latent dynamics and combining them during action selection.
These results establish the value of explicit costs for guiding progress through \mbox{partially observed spaces.}
\end{multicols}
\end{abstract}
    \end{minipage}\par
}{}{\PackageError{teaser}{Could not add the teaser to the title block}{Check the definition of \string\@maketitle.}}
\makeatother

\begin{document}
\raggedbottom
\setcounter{dbltopnumber}{1}
\finalhyphendemerits=100000
\begingroup
\setlength{\textfloatsep}{10pt plus 2pt minus 2pt}
\setlength{\dbltextfloatsep}{10pt plus 2pt minus 2pt}
\setlength{\floatsep}{8pt plus 2pt minus 2pt}
\setlength{\dblfloatsep}{8pt plus 2pt minus 2pt}
\captionsetup{skip=5pt}
\makeatletter
\renewcommand{\paragraph}{\@startsection{paragraph}{4}{\z@}%
  {1.5ex plus .5ex minus .2ex}{-1em}{\normalfont\normalsize\bfseries}}
\makeatother
\maketitle
\clearpage
\section{Introduction}
\label{sec:intro}

Robots navigating indoor environments observe their surroundings through local first-person views.
In image-goal navigation, the destination is specified by another image, and reaching it may require traversing doorways, corridors,
and intermediate rooms whose connectivity is only partly observed.
We call this setting navigation \textbf{inside the maze} (Fig.~\ref{fig:motivation}(a)).
The agent must evaluate actions using its available visual history, the goal image, and experience acquired during training.
In top-down navigation benchmarks such as Two-Rooms~\cite{sobal2025pldm} and the visual PointMaze adaptation used by DINO-WM~\cite{fu2020d4rl,zhou2025dinowm}, the observation exposes the maze layout, including walls and passages, providing an \textbf{outside-the-maze} setting.
Inside the maze, the route unfolds through successive local views.

Joint-embedding predictive architectures (JEPAs) predict target
representations from observed context~\cite{assran2023ijepa}.
Action-conditioned latent world models apply this principle to visual
planning~\cite{assran2025vjepa2,zhou2025dinowm}, often scoring imagined
outcomes against a goal embedding~\cite{sobal2025pldm,maes2026leworldmodel}.
When the goal lies beyond the planning horizon, an imagined trajectory ends at an intermediate viewpoint.
Approaching a doorway or entering another room can shorten the remaining route while producing a view that differs substantially from the goal image.
We find that latent-similarity costs can misrank candidate trajectories by their remaining geodesic distance to the goal.
We propose NavLWM, which addresses this progress-evaluation problem by learning an explicit remaining-distance cost jointly with latent dynamics.
A complementary blocked-motion cost accounts for obstacles along candidate trajectories (Fig.~\ref{fig:motivation}(b)).

Our diagnostics connect explicit distance prediction to improved candidate evaluation and movement across spaces.
In a FourRooms diagnostic with local observations, distance supervision increases cross-room success from 2.1\% to 27.6\%, with similar same-room performance.
Controlled comparisons in first-person indoor environments show that
distance supervision improves the shared predictive model, while
distance scoring improves candidate ranking even when the checkpoint
and imagined rollouts are held fixed.
These results support using learned remaining distance to evaluate intermediate actions that advance toward the goal through locally observed spaces (Fig.~\ref{fig:motivation}(c)).

Distance-guided plans can still contain blocked forward motions that consume the action budget and interrupt progress.
We find that learning blocked-motion risk alongside distance reduces these interruptions and improves arrival success (Fig.~\ref{fig:motivation}(d)).
NavLWM uses a \textit{goal-conditioned distance head} to estimate remaining geodesic distance at the rollout endpoint and an \textit{action-conditioned collision head} to predict blocked-motion risk along the rollout.
Simulator-derived targets supervise both heads and the shared trainable representation and dynamics.
During planning, terminal distance and accumulated risk score candidate action sequences.
The agent executes the first action and replans from the next observation.

On 200 Gibson image-goal episodes across 34 scenes, comprising 100 seen-scene and 100 held-out-scene episodes, learning and planning with explicit distance costs increases arrival success from 40.5\% to 62.5\%.
Incorporating blocked-motion prediction and its corresponding planning cost further raises success to 71.0\%.
Figure~\ref{fig:motivation}(e) compares it with the evaluated world-model baselines.

Our contributions are threefold: First, we show that latent-similarity costs can misrank goal-directed actions in partially observed spaces;
Second, we propose a task-directed latent world model that uses task-specific losses and explicit planning costs to align world model learning with goal-directed navigation;
Third, we show that these costs improve cross-space progress and motion execution through controlled candidate comparisons, closed-loop navigation, and training and planning ablations.
\begin{figure*}[t]
    \centering
    \includegraphics[width=\textwidth]{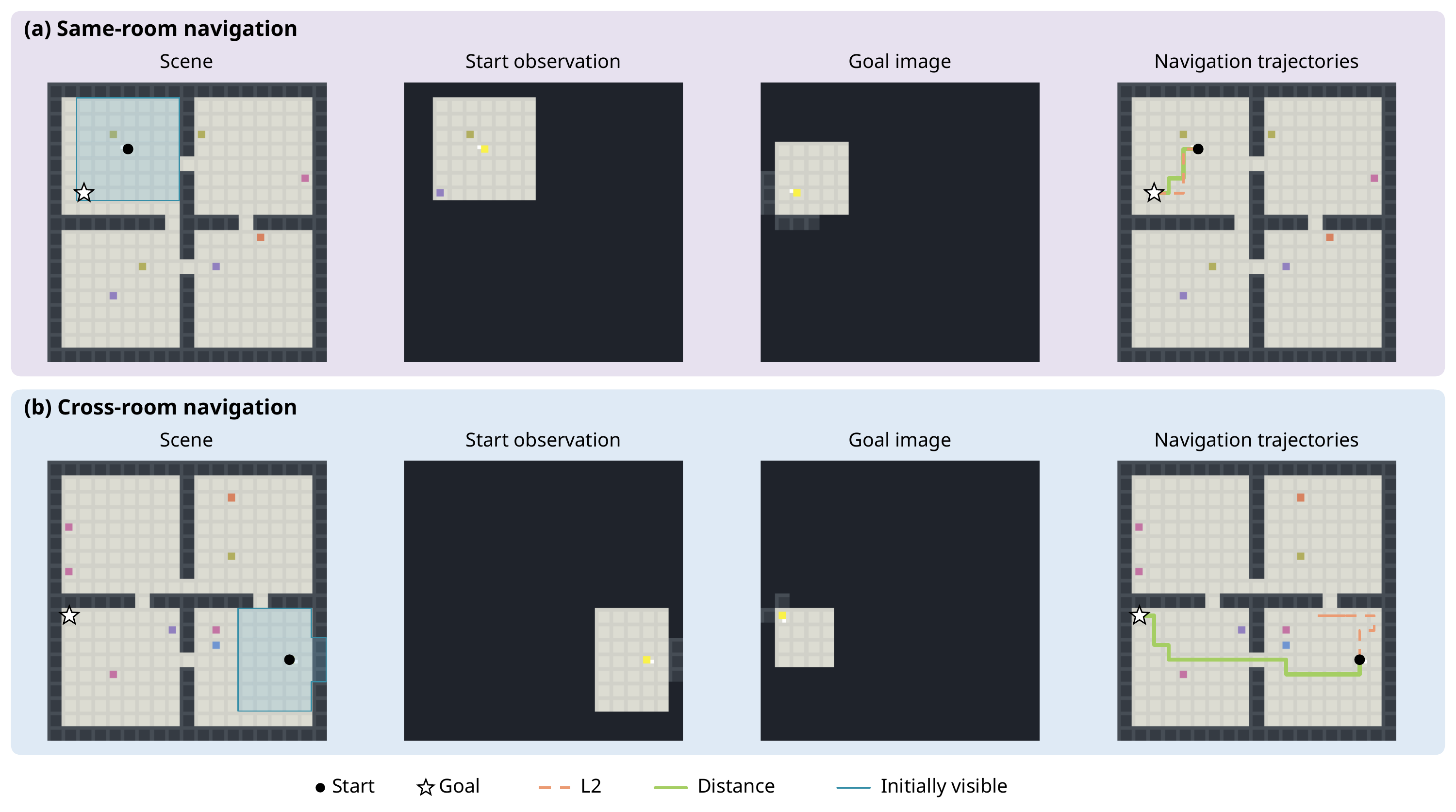}
    \caption{Navigation from partial observations in FourRooms. (a) A same-room task and (b) a cross-room task from different held-out layouts. Scene visualizes the layout and marks the initially visible cells in cyan. Start observation and Goal image show the model inputs. In the cross-room example, Distance reaches the goal in 28 actions. L2 remains in the initial room and exhausts its action budget.}
    \label{fig:fourrooms}
\end{figure*}

\section{Related Work}
\label{sec:related_work}

\paragraph{World models for visual navigation.}
Latent dynamics models support control by predicting the consequences of actions before execution~\cite{hafner2019planet,hafner2020dreamer}.
Recent visual planners use pretrained spatial features or learn representations and dynamics jointly from offline trajectories~\cite{zhou2025dinowm,sobal2025pldm,maes2026leworldmodel}.
For navigation, Pathdreamer predicts observations at unseen viewpoints~\cite{koh2021pathdreamer}, and action-conditioned navigation world models evaluate candidate trajectories toward image goals~\cite{bar2025nwm,zhang2026rae}.
NavWAM jointly represents future observations, goal-progress values, and action chunks for navigation~\cite{azuma2026navwam}.
Our work studies how explicit navigation costs evaluate imagined trajectories when the agent observes only part of the route to its goal.

\paragraph{Learned costs for goal-directed planning.}
Learned reachability and graph-derived distances connect visual observations through achievable paths~\cite{eysenbach2019sorb,yang2020plan2vec}.
For latent world models, trajectory reachability metrics~\cite{li2026trm} and TEMPO~\cite{moukheiber2026tempo} learn costs from temporal relationships in recorded trajectories.
These studies establish the importance of evaluating progress toward goals that extend beyond a short planning horizon.
In image-goal navigation, Monotone Cost Ranking shapes latent-similarity costs using the deviation of perturbed action sequences from recorded trajectories~\cite{chahe2026mcr}.
Interaction-derived collision and terrain outcomes also provide planning objectives for navigation~\cite{kahn2020badgr}.
We study explicit remaining-distance and blocked-motion predictions in partially observed navigation.
Simulator-derived targets give these costs direct navigation semantics, and their supervision also updates the shared latent representation and dynamics.

\paragraph{Navigation from partial observations.}
Visual navigation policies learn goal-directed behavior across environments and robot embodiments~\cite{shah2023gnm,shah2023vint,sridhar2024nomad}.
Spatial belief maps integrate local observations for planning~\cite{gupta2017cognitive}, while topological memories represent observed places and their connectivity~\cite{savinov2018sptm,chaplot2020topological}.
Learned goal models can guide exploration with topological memory~\cite{shah2021recon}, and latent prediction over global spatiotemporal memory supports exploration and navigation~\cite{ieong2026glam}.
Our agent uses a finite visual history and a goal image without constructing an explicit map at inference.
Within this setting, we examine how navigation costs assign value to intermediate actions, support movement across locally observed spaces, and account for blocked motion.
\section{Navigation Inside the Maze}
\label{sec:diagnosis}



Navigation inside the maze requires evaluating intermediate actions from incomplete views of the route.
Approaching a doorway or entering another room can reduce the remaining distance to a goal while producing a view that remains
visually distinct from the goal image.
A planning cost should capture this intermediate progress.

Predictive latents capture changes in viewpoint and appearance, whose magnitude need not track navigation progress.
Under partial observations, explicit distance and blocked-motion readouts evaluate the task consequences of imagined actions using the available visual history.

We illustrate this problem in partially observed FourRooms (Fig.~\ref{fig:fourrooms}).
The agent observes a wall-occluded $7\times7$ neighborhood within a $19\times19$ layout, and the goal image uses the same
observation process.
The fixed canvas preserves localization, and unobserved cells remain hidden.
Two models share the visual architecture and prediction objective.
L2 plans with terminal latent similarity;
Distance additionally learns the shortest remaining action distance, including turns, and uses this estimate for planning.
Both use five history observations and a five-action horizon, evaluating all 243 action sequences at each decision.

As Figure~\ref{fig:fourrooms_outcomes} shows, cross-room success increases from 2.1\% with L2 to 27.6\% with Distance, with similar aggregate same-room success.
Among the 384 cross-room episodes, the fraction that enters another room increases from 5.7\% with L2 to 47.9\% with Distance.
Figure~\ref{fig:fourrooms}(b) gives a qualitative illustration of the resulting difference in crossing a doorway toward the goal.
Detailed outcomes, candidate-ranking metrics, and distance-stratified results appear in Supplement~\ref{sec:supp_toy}.
These findings motivate explicit distance estimates for valuing intermediate actions in partially observed navigation.
For first-person indoor navigation, we additionally learn blocked-motion risk to account for local obstacles along candidate trajectories.

\begin{figure}[t]
    \centering
    \includegraphics[width=\columnwidth]{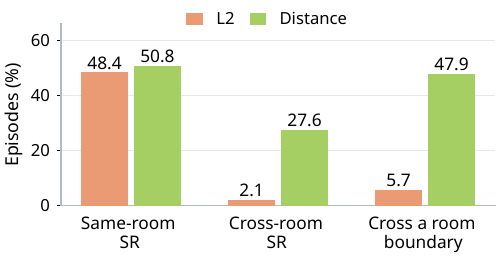}
    \caption{FourRooms navigation outcomes.
    Same-room success uses 128 episodes; cross-room success and the fraction that cross a room boundary use the same 384 cross-room episodes.
    Both models are evaluated on tasks from 64 held-out layouts.}
    \label{fig:fourrooms_outcomes}
\end{figure}




\section{Learning Explicit Navigation Costs}
\label{sec:method}

\begin{figure*}[t]
    \centering
    \includegraphics[width=\textwidth]{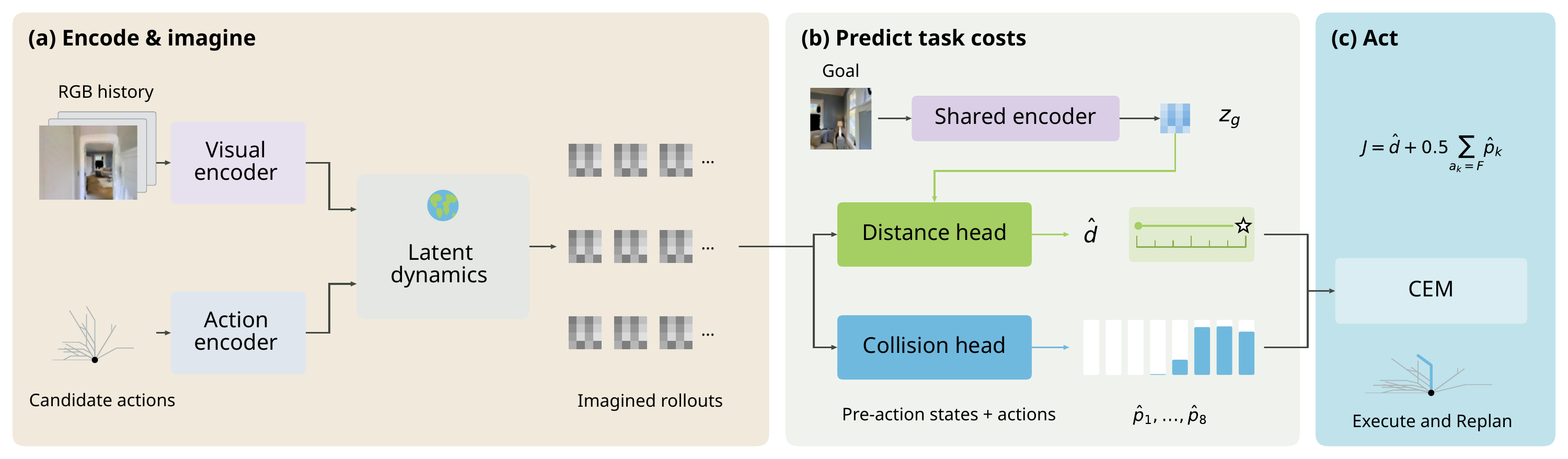}
    \caption{\textbf{NavLWM overview} (a) Visual and action encoders condition autoregressive latent dynamics on RGB history and candidate actions. (b) The distance head combines imagined latents with the goal representation to estimate remaining geodesic distance. The collision head scores blocked-motion risk from each pre-action latent and its proposed action. Both costs are learned alongside visual prediction. (c) CEM selects a sequence using terminal distance and accumulated collision risk. The agent executes the first action and replans.}
    \label{fig:architecture}
\end{figure*}

NavLWM follows an action-conditioned JEPA formulation and learns explicit
costs for first-person image-goal navigation.
Remaining goal distance measures progress beyond the rollout endpoint, and blocked-motion risk accounts for local obstacles along the candidate trajectory.
Figure~\ref{fig:architecture} summarizes encoding and imagination (a), cost prediction (b), and action selection (c).

\subsection{Observation History and Latent Rollouts}
\label{sec:representation}

The agent receives an observation and action history
$h_t=(o_{t-H+1:t},a_{t-H+1:t-1})$ and a goal image $o_g$.
A frozen DINOv2 backbone~\cite{oquab2023dinov2} extracts spatial features from each image.
Spatial pooling and a trainable projection produce
\begin{equation}
    z_t =
    P_{\theta}\!\left(E_{\mathrm{frozen}}(o_t)\right)
    \in \mathbb{R}^{N\times D},
    \label{eq:spatial_representation}
\end{equation}
with $N=16$ tokens and $D=256$ channels.
The same visual encoder and projection produce the goal representation $z_g$.

For a candidate action sequence
$\mathbf{a}=(a_t,\ldots,a_{t+K-1})$,
the action-conditioned model predicts
\begin{equation}
    \hat z_{t+1:t+K}=F_{\theta}(h_t,\mathbf{a}).
    \label{eq:latent_rollout}
\end{equation}
Prediction is autoregressive: each predicted frame enters the rolling context used for the next step, together with the aligned actions.

Our indoor model uses $H=8$ history observations and $K=8$ predicted actions, a frozen DINOv2-S/14 backbone with
$224\times224$ RGB inputs, and a six-block dynamics predictor.
Supplement~\ref{sec:supp_architecture} provides the architecture and action-conditioning details.

\subsection{Estimating Remaining Goal Distance}
\label{sec:distance_head}

A short imagined trajectory often ends before the agent reaches its destination.
We evaluate this intermediate endpoint through its estimated remaining geodesic distance to the goal:
\begin{equation}
    \hat d_{t+K}
    =
    D_{\theta}\!\left(\hat w_{t+K},z_g\right),
    \label{eq:distance_prediction}
\end{equation}
where $\hat w_{t+K}$ contains the most recent $H$ latent frames after the rollout.
For $H=K=8$, these are the eight predicted frames.
The observed history influences this estimate through the history-conditioned dynamics.

The head matches each frame to the goal tokens using
cross-attention, pools the spatial tokens, and combines the resulting vectors with causal temporal attention.
Its final temporal output predicts terminal distance.
For candidates sharing a starting state, a smaller true remaining distance corresponds to greater route progress.
Learning this quantity provides a navigation target for evaluating intermediate viewpoints across spaces.

Training targets are simulator geodesic distances from the corresponding physical states to the goal.
We supervise both real observation windows and autoregressive latent windows using a Smooth L1 objective.
Distances are standardized with training-set statistics.
At planning time, predictions are converted to meters and clamped to be nonnegative.

\subsection{Accounting for Blocked Motion}
\label{sec:collision_head}

The distance cost evaluates the remaining route from a candidate endpoint to the goal.
We additionally score the risk of blocked forward motion along that plan.
For each rollout step,
\begin{equation}
    \hat p_{t+k}
    =
    \sigma\!\left(
        C_{\theta}(\tilde z_{t+k-1},a_{t+k-1})
    \right),
    \label{eq:collision_prediction}
\end{equation}
where $\tilde z_{t+k-1}$ is the observed latent at the first step and the predicted pre-action latent at subsequent steps.
The collision head attention-pools the spatial tokens,
concatenates the result with the action embedding, and applies a small MLP.

A forward transition is labeled blocked when its realized
horizontal endpoint deviates by more than $0.05$\,m from the intended endpoint.
This definition includes arrested motion and contact-induced sliding.
We supervise encoded pre-action states and imagined pre-action states using the corresponding simulator outcomes.
Additional action branches simulated from training states provide labels for alternative motions.
Weighted binary cross-entropy emphasizes blocked examples and is evaluated on forward actions.
The sigmoid outputs serve as risk scores that are accumulated over proposed forward motions during planning.

\subsection{Learning Costs with Visual Dynamics}
\label{sec:joint_learning}

The training objective combines visual prediction with the two navigation targets:
\begin{equation}
    \mathcal L
    =
    \mathcal L_{\mathrm{visual}}
    +
    \lambda_d\mathcal L_{\mathrm{distance}}
    +
    \lambda_c\mathcal L_{\mathrm{collision}}.
    \label{eq:joint_objective}
\end{equation}
Visual prediction matches imagined latents to encoded future observations with detached targets.
Distance and collision losses supervise real and imagined inputs, including simulator-labeled candidate branches.

After auxiliary-head warmup, task gradients update the trainable projection and dynamics together with the heads.
The pretrained visual backbone remains frozen.
This connects the learning of imagined action consequences to the navigation quantities used to evaluate them.
Section~\ref{sec:component_results} examines this connection through a control that blocks task gradients into the shared model.

Geodesic distances and blocked-motion labels are used during training.
Inference uses RGB observations, previous actions, and the goal image.
Supplement~\ref{sec:supp_losses} and Supplement~\ref{sec:supp_training} specify the losses, candidate supervision, and optimization schedule.

\subsection{Planning with Explicit Navigation Costs}
\label{sec:planning}

For each candidate action sequence, we combine terminal distance with accumulated blocked-motion risk:
\begin{equation}
    \begin{split}
        J(\mathbf{a})
        &=
        \hat d_{t+K}
        +
        \beta
        \sum_{k=1}^{K}
        \hat p_{t+k}.
    \end{split}
    \label{eq:planning_cost}
\end{equation}
When evaluating the planning cost, we set $\hat p_{t+k}=0$ for turn actions.
We use $\beta=0.5$ in the main indoor experiments.
The distance term guides progress toward the goal beyond the imagined endpoint.
The accumulated risk term penalizes proposed forward motions predicted to encounter obstacles.


The planner uses the cross-entropy method (CEM) with two iterations, 256 candidates, and 16 elites per iteration.
It executes the first action of the selected sequence, incorporates the next observation, and replans.
All three main configurations share the same planning budget and action constraints.
Supplement~\ref{sec:supp_planning} gives the sampling details.
\section{Experiments}
\label{sec:experiments}

\subsection{Experimental Setup}
\label{sec:experimental_setup}

\paragraph{Environment and benchmark.}
We evaluate image-goal navigation in Gibson environments~\cite{xia2018gibson} using Habitat~\cite{savva2019habitat}.
The benchmark contains 200 fixed episodes across 34 scenes.
It includes 100 episodes from seen scenes and 100 from held-out scenes, with 68 easy, 66 medium, and 66 hard episodes.
Seen and held-out partitions are defined relative to our training split.

Training uses 32,400 trajectories from 72 Gibson training scenes, with another 3,600 trajectories reserved for validation.
Our action set comprises $0.25$\,m forward motion and $30^\circ$ left and right turns.
Supplement~\ref{sec:supp_data} details collection, sensors, goals, and episode selection.

\paragraph{Evaluation protocol.}
We report first-arrival success at a geodesic distance of at most one meter.
SPL uses the trajectory prefix ending at first arrival.
Our models receive 120 discrete actions per episode.
ViNT and NoMaD use their native continuous controllers for up to 600 updates, corresponding to the same 30\,m maximum forward-travel budget.
Supplement~\ref{sec:supp_evaluation} specifies the metrics and each baseline's action and termination protocol.

\paragraph{Model comparisons.}
Our primary comparison uses three independently trained models sharing the visual representation and dynamics architecture.
\emph{L2} uses visual prediction and scores candidates by the mean squared distance between predicted terminal tokens and goal tokens.
\emph{Distance} adds distance supervision and plans with predicted distance.
\emph{Distance+Collision}, our full NavLWM model, additionally learns collision risk and uses Eq.~\ref{eq:planning_cost}.
These comparisons evaluate the complete training and planning configurations.
The agent plans from a finite history of local RGB observations and the goal image.

We also compare against latent world models and visual navigation policies.
Training, checkpoint selection, and inference for each external baseline are specified in Supplement~\ref{sec:supp_baselines}.

\subsection{Navigation Performance}
\label{sec:main_results}

\paragraph{Ablation studies.}
Table~\ref{tab:components} evaluates explicit navigation costs through three independently trained configurations with the
same visual architecture and planning budget.
L2 is the prediction-only ablation of our architecture.
Adding distance supervision increases arrival success from 40.5\% to 62.5\% and SPL from 0.310 to 0.515.
Held-out success increases from 38.0\% to 58.0\%.
The overall success improvement is 22.0 percentage points, with a paired scene-bootstrap 95\% interval of $[14.5,30.1]$.
Adding collision supervision raises overall success to 71.0\%, held-out success to 62.0\%, and SPL to 0.560.
The improvement is consistent across three independent training seeds, with mean arrival success rates of 38.5\%, 62.0\%, and 68.2\% for L2, Distance, and NavLWM, respectively Supplement~\ref{sec:supp_seed_robustness}.
These results establish the benefit of explicit navigation costs in the evaluated partially observed setting.
Section~\ref{sec:component_results} separates the effects of task supervision and inference-time scoring.

\paragraph{External comparisons.}
Table~\ref{tab:main_results} places these results alongside world-model baselines and navigation policy references.
Arrival success is 42.0\% for DINO-WM, 39.0\% for LeWorldModel, 23.5\% for NWM, and 21.0\% for RAE-NWM.
DINO-WM is a separate baseline from our L2 ablation.
The RFSG policy reference achieves 77.5\% success.
Training data, checkpoint selection, and control interfaces are specified in Supplement~\ref{sec:supp_baselines}.

\begin{table}[t]
    \centering
    \small
    \setlength{\tabcolsep}{4pt}
    \begin{tabular}{lrrrr}
        \toprule
        Model & SR & Hard SR & SPL & Blocked \\
        \midrule
        L2 & 40.5 & 19.7 & 0.310 & 50.0 \\
        Distance & 62.5 & 37.9 & 0.515 & 35.4 \\
        Distance+Collision & 71.0 & 60.6 & 0.560 & 17.8 \\
        \midrule
        D+C, detached & 52.0 & 31.8 & 0.421 & 34.0 \\
        \bottomrule
    \end{tabular}
    \caption{
        Model variants on the same 200 navigation episodes.
        SR, hard-task SR, and blocked-action rates are percentages.
        Blocked-action rates use all executed actions as the denominator.
        The detached control trains both task heads while blocking their gradients into the shared projection and dynamics.
    }
    \label{tab:components}
\end{table}

\begin{table}[t]
    \centering
    \small
    \setlength{\tabcolsep}{3.5pt}
    \begin{tabular}{lrrrr}
        \toprule
        Method & SR & Seen & Unseen & SPL \\
        \midrule
        \multicolumn{5}{l}{\textit{World models}} \\
        RAE-NWM~\cite{zhang2026rae}
            & 21.0 & -- & -- & 0.170 \\
        NWM~\cite{bar2025nwm}
            & 23.5 & -- & -- & 0.148 \\
        DINO-WM (retrained)~\cite{zhou2025dinowm}
            & 42.0 & 47.0 & 37.0 & 0.321 \\
        LeWorldModel (retrained)~\cite{maes2026leworldmodel}
            & 39.0 & 54.0 & 24.0 & 0.324 \\
        \textbf{NavLWM (Ours)}
            & \textbf{71.0} & \textbf{80.0} & \textbf{62.0} & \textbf{0.560} \\
        \midrule
        \multicolumn{5}{l}{\textit{Navigation policy references}} \\
        ViNT~\cite{shah2023vint}
            & 13.0 & -- & -- & 0.117 \\
        NoMaD~\cite{sridhar2024nomad}
            & 24.0 & -- & -- & 0.190 \\
        RFSG~\cite{feng2025rfsg}
            & 77.5 & -- & -- & 0.717 \\
        \bottomrule
    \end{tabular}
    \caption{
    Indoor image-goal navigation on 200 fixed episodes.
    Success rates are percentages under the one-meter arrival protocol.
    DINO-WM and LeWorldModel are trained on our corpus;
    other baselines use released checkpoints.
    Seen and Unseen are defined relative to our training corpus.
    Dashes mark released-checkpoint models, for which this training-set distinction does not apply.
    Overall SR and SPL use all 200 episodes for every model.
    More details appear in Supplement~\ref{sec:supp_baselines}.
    }
    \label{tab:main_results}
\end{table}

\subsection{Learning and Using Explicit Costs}
\label{sec:component_results}

We examine how task supervision shapes the shared predictive model and how learned costs evaluate its imagined action consequences.

\paragraph{Distance training and planning.}
Table~\ref{tab:distance_train_plan} separates two comparisons on the same 200 episodes.
With L2 planning, adding distance supervision raises SR from 40.5\% to 51.5\%.
Holding the Distance checkpoint fixed, switching to its distance estimate raises SR to 62.5\%, a paired gain of 11.0 points with a scene-bootstrap 95\% interval of $[3.5,18.6]$.
These results support both task supervision of the predictive model and explicit scoring at inference.

\begin{table}[t]
    \centering
    \small
    \setlength{\tabcolsep}{6pt}
    \begin{tabular}{llr}
        \toprule
        Training & Planning & SR (\%) \\
        \midrule
        Visual only & L2 & 40.5 \\
        Visual + distance & L2 & 51.5 \\
        Visual + distance & Distance & 62.5 \\
        \bottomrule
    \end{tabular}
    \caption{Distance supervision and planning cost on 200 episodes.
    The last two rows share the Distance checkpoint and change only
    the scoring objective. Planning budgets are identical.}
    \label{tab:distance_train_plan}
\end{table}

\begin{figure*}[t]
    \centering
    \includegraphics[width=\textwidth]{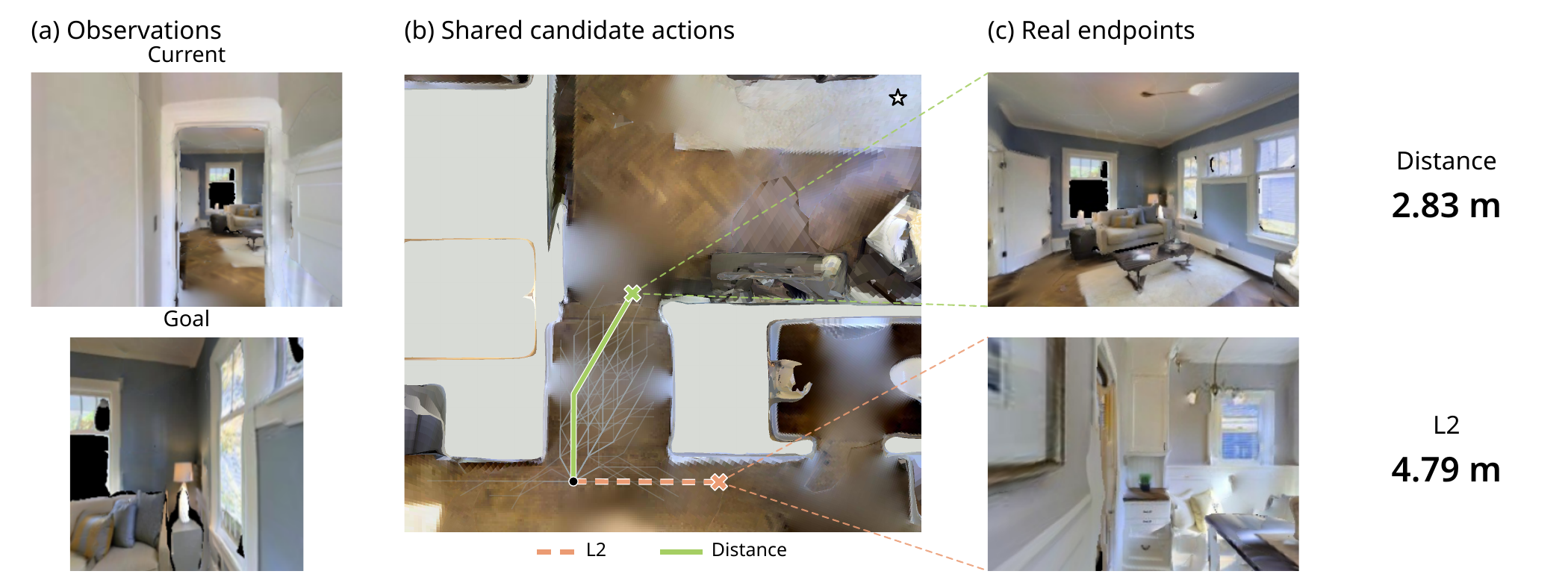}
    \caption{Choosing a passage from partial observations. The independently trained L2 and Distance models receive the same observation history and goal image. They score the same 98 collision-free eight-action candidates using their imagined rollouts.
    Gray paths show simulator-realized candidate outcomes, and colored paths show the selected sequences.
    L2 stays in the current region, ending 4.79\,m from the goal, while Distance crosses the passage and ends 2.83\,m away.}
    \label{fig:candidate_choices}
\end{figure*}

\paragraph{Scoring identical imagined rollouts.}
\label{sec:fixed_rollout_ranking}
We fix the Distance checkpoint and compare L2 and distance scoring on the same predicted rollouts from common partial observation histories and goal images.
Using the collision-free candidate pools described in Sec.~\ref{sec:candidate_analysis}, distance scoring reduces endpoint regret from 0.778 to 0.474\,m over 172 states.
Regret measures the selected endpoint's excess geodesic distance over the best candidate in its pool.
Pairwise ranking accuracy, agreement with true endpoint-distance ordering, increases from 54.5\% to 71.7\% over the 165 states with qualifying pairs.
Thus the same imagined representations support better progress evaluation when read through the learned distance cost.
Supplement~\ref{sec:supp_candidates} specifies the shared pools and metric definitions.

\paragraph{Learning the shared predictive model.}
A matched Distance+Collision control detaches the inputs to both task heads, so the shared projection and dynamics receive only visual-prediction gradients.
The heads retain their supervision, and architecture and planning settings match the full model.
This control achieves 52.0\% overall and 49.0\% held-out success, compared with 71.0\% and 62.0\% for joint training (Table~\ref{tab:components}).
Task gradients therefore contribute to learning the predictive model used by the explicit costs.

\paragraph{Combining progress and feasibility.}
We fix the final Distance+Collision checkpoint and compare four planning costs with the same horizon, CEM settings, and 200 episodes (Table~\ref{tab:fixed_model_costs}).
Distance plus collision achieves 71.0\% SR, compared with 54.5\% for L2, 57.0\% for distance alone, and 58.5\% for L2 plus collision.
All four costs use representations and dynamics trained with both task losses; the Distance-trained checkpoint in Table~\ref{tab:distance_train_plan} is evaluated separately.
Scaled L2 plus collision produces the lowest blocked-action rate, while distance plus collision achieves the highest arrival success.
These results highlight the complementary roles of goal progress and local motion risk.
Supplement~\ref{sec:supp_fixed_costs} details the fixed-checkpoint controls and validation-based scaling for L2 plus collision.

\begin{table}[t]
    \centering
    \small
    \setlength{\tabcolsep}{3.5pt}
    \begin{tabular}{cccrrrr}
        \toprule
        \multicolumn{3}{c}{Planning cost}
        & SR & Unseen & SPL & Blocked \\
        \cmidrule(lr){1-3}
        L2 & Distance & Collision & & & & \\
        \midrule
        $\checkmark$ & &
            & 54.5 & 54.0 & 0.445 & 29.0 \\
        & $\checkmark$ &
            & 57.0 & 48.0 & 0.446 & 35.8 \\
        $\checkmark$ & & $\checkmark$
            & 58.5 & 60.0 & 0.444 & \textbf{10.4} \\
        & $\checkmark$ & $\checkmark$
            & \textbf{71.0} & \textbf{62.0}
            & \textbf{0.560} & 17.8 \\
        \bottomrule
    \end{tabular}
    \caption{
        Planning objectives applied to the same checkpoint of the final Distance+Collision model.
        Collision denotes accumulated blocked-motion risk.
        SR, unseen-scene SR, and blocked-action rates are percentages.
        Blocked-action rates use all executed actions as the denominator.
    }
    \label{tab:fixed_model_costs}
\end{table}

\begin{figure*}[t]
    \centering
    \includegraphics[width=\textwidth]{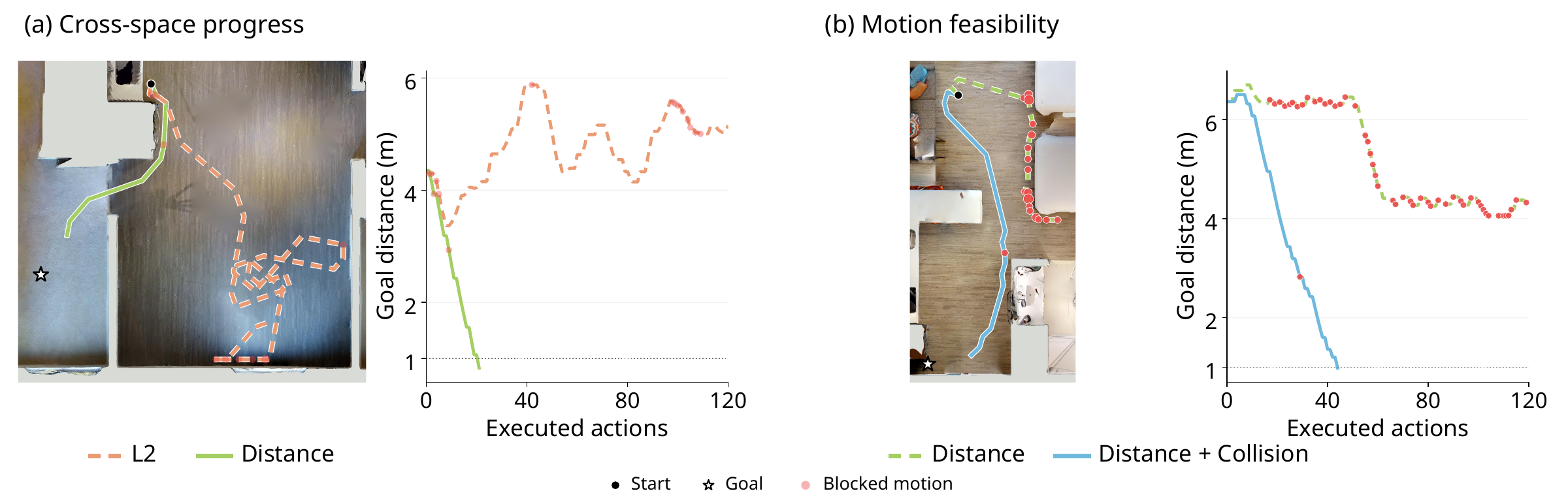}
    \caption{Explicit navigation costs support progress and reduce blocked motion. (a) Distance enters the goal region. L2 continues moving in the adjacent space. (b) Distance accumulates repeated blocked forward actions. Distance+Collision reaches the goal.}
    \label{fig:navigation_trajectories}
\end{figure*}

\subsection{Valuing Cross-Space Progress}
\label{sec:candidate_analysis}
\label{sec:cross_space_behavior}

We examine whether explicit distance estimates improve the evaluation of intermediate actions when observations reveal only part of the route.

\paragraph{Progress beyond the rollout horizon.}
An eight-action rollout permits at most two meters of forward travel.
With the one-meter arrival threshold, goals initially more than three meters away require progress beyond this first rollout.
This applies to 132 of the 200 benchmark episodes.
Table~\ref{tab:horizon_distance} groups all episodes by initial geodesic distance.
On the 132 longer tasks, success increases from 31.1\% with L2 to 50.8\% with Distance and 69.7\% with Distance+Collision.
These outcomes show improved goal reaching when planning must evaluate intermediate endpoints and continue through subsequent replanning.
For the 68 nearer tasks, Distance achieves the highest success, at 85.3\%, compared with 73.5\% for Distance+Collision.
The combined configuration therefore benefits the longer tasks most, while the nearer group favors distance-only guidance.
We next examine progress evaluation at common states and candidate pools.

\begin{table}[t]
    \centering
    \small
    \setlength{\tabcolsep}{3.5pt}
    \begin{tabular}{lrrrr}
        \toprule
        Initial distance & Episodes & L2 & Distance & Distance+Collision \\
        \midrule
        Up to 3\,m & 68 & 58.8 & \textbf{85.3} & 73.5 \\
        Above 3\,m & 132 & 31.1 & 50.8 & \textbf{69.7} \\
        \bottomrule
    \end{tabular}
    \caption{Arrival success rates (\%) by initial geodesic distance on the
    same 200 benchmark episodes.
    The three-meter boundary combines the maximum two-meter rollout travel
    with the one-meter arrival threshold.}
    \label{tab:horizon_distance}
\end{table}

\paragraph{Shared-state candidate evaluation.}
We evaluate the models at 204 common states across 34 scenes.
Each state supplies the same observation history, goal image, and 256 eight-action candidates.
Each model scores its own imagined rollouts and selects the lowest-cost sequence.
Simulator execution provides the true endpoint distances and blocked-motion labels.

Restricting the pools to collision-free sequences retains 172 states.
Distance reduces endpoint regret from 0.808 to 0.474 meters.
On the full pools, progress accuracy increases from 57.3\% to 66.9\%.
This metric measures agreement between predicted cost ordering and true endpoint-distance ordering.
These comparisons show improved progress evaluation among candidate actions generated from the same partial observations.
Section~\ref{sec:fixed_rollout_ranking} isolates the scoring rule on a single checkpoint; Supplement~\ref{sec:supp_candidates} provides the complete results and metric definitions.

\paragraph{Valuing a passage.}
Figure~\ref{fig:candidate_choices} illustrates how the two costs guide passage selection from the same partial observations.
The current image offers a doorway view of the adjoining space, and the goal image depicts a viewpoint farther inside.
L2 selects motion within the current region.
Distance selects a candidate that crosses the passage and ends closer to the goal.
The simulator-realized endpoint observations show the views reached by these choices.
This example connects the value of an intermediate passage to the partially observed FourRooms diagnostic in Sec.~\ref{sec:diagnosis}.

\paragraph{Movement across spaces.}
We compare region entry in 55 single-floor episodes whose starts and goals occupy different geometric regions.
Each L2--Distance pair is evaluated over equally long prefixes, ending at the shorter of its two executed trajectories.
The model with distance as planning cost enters a previously unvisited region in 33 episodes and the goal region in 30, compared with 21 and 16 episodes for L2.
These transitions connect improved candidate evaluation to goal-directed movement beyond the starting space.
Figure~\ref{fig:navigation_trajectories}(a) illustrates this behavior together with the resulting decrease in goal distance.
Supplement~\ref{sec:supp_regions} specifies region construction and entry criteria.

\balance
\subsection{Accounting for Blocked Motion}
\label{sec:motion_execution}

Explicit distance guides plans toward the destination.
We examine how collision supervision affects the execution of this progress.

Across the 204 shared states, adding collision supervision reduces the mean number of blocked forward actions in selected eight-step sequences from 1.892 to 1.206.
In closed-loop navigation, the fraction of all executed actions marked blocked decreases from 35.4\% to 17.8\%.
Hard-task arrival success increases from 37.9\% to 60.6\%.

Figure~\ref{fig:navigation_trajectories}(b) illustrates the corresponding execution behavior.
Distance accumulates 49 blocked actions and exhausts its budget before arrival.
Distance+Collision reaches the goal with one blocked action.
Together, the candidate and closed-loop results show how blocked-motion prediction helps account for local obstacles along goal-directed plans.
Supplement~\ref{sec:supp_qualitative} provides additional paired trajectories and failure cases.

\section{Conclusion}
\label{sec:conclusion}

We studied explicit navigation costs for latent world models planning inside the maze.
Partially observed FourRooms and first-person indoor navigation revealed progress-evaluation errors in latent-similarity planning.
Learning remaining goal distance improved candidate ranking and movement across spaces.
Adding blocked-motion prediction reduced obstacle-induced interruptions and increased arrival success.
Training and planning ablations further showed the value of learning these costs with the shared predictive model and combining them during action selection.
Our results establish explicit navigation costs as an effective interface between latent prediction and goal-directed decisions from partial observations.

\clearpage
\nobalance
\endgroup
\section{Acknowledgements}
\label{sec:ack}

The work was supported in part through NSF grant 2238968, and by NYU IT High Performance Computing resources, services, and staff expertise.
This research was also supported by the NVIDIA RTX 6000 Ada GPUs awarded to the AI4CE lab via the NVIDIA Academic Grant Program.
{
    \small
    \bibliographystyle{ieeenat_fullname}
    \bibliography{main}
}

\clearpage
\setcounter{page}{1}
\renewcommand{\thepage}{S\arabic{page}}
\maketitlesupplementary

This supplement documents the learning and planning protocols for explicit
navigation costs, the indoor benchmark and external baselines, and the
diagnostics supporting the main paper.
Supplement~\ref{sec:supp_fixed_costs} details the planning objectives applied
to a fixed model; Supplement~\ref{sec:supp_toy} expands the FourRooms results;
and Supplement~\ref{sec:supp_candidates} reports candidate evaluation,
collision-free comparisons, and movement across regions.

\section{Model and Optimization Details}
\label{sec:supp_model}

\subsection{Architecture}
\label{sec:supp_architecture}

The indoor navigation model uses a frozen DINOv2-S/14 encoder.
RGB images are resized to $224\times224$ with bicubic interpolation
and normalized with ImageNet statistics.
The $16\times16$ patch grid has 384 channels.
Average pooling with a $4\times4$ kernel and stride produces
16 spatial tokens.
A trainable projector applies LayerNorm, a $384\rightarrow2048$
linear layer, GELU, and a $2048\rightarrow256$ linear layer.
Learned spatial embeddings are added to the projected tokens.
History and goal images share this encoder and projector.

The dynamics predictor contains six factorized transformer blocks
of width 256, with eight attention heads, feed-forward width 1,024,
and dropout 0.1.
Each block applies spatial attention within a frame and causal
temporal attention across frames.
Learned temporal embeddings identify positions within the
eight-frame context.
Three-component action commands are standardized with training
statistics and embedded by a $3\rightarrow512\rightarrow256$
network with SiLU activation.
Action embeddings modulate the predictor through adaptive LayerNorm
with initially zero residual gates.
The final frame passes through LayerNorm and a
$256\rightarrow2048\rightarrow256$ prediction projector with GELU.
Autoregressive prediction maintains a rolling eight-frame context.

The distance head first applies two blocks of cross-attention from
each frame's tokens to the goal tokens, using eight heads and
feed-forward width 1,024.
Attention pooling produces one vector per frame.
Two causal temporal transformer blocks combine these vectors,
and the final temporal output predicts a scalar normalized distance.
The indoor head receives the most recent eight latent frames.
At the end of an eight-action rollout, its input consists of eight
imagined frames, whose predictions are conditioned on the observed history.
For real-window supervision, it receives eight encoded observations.
The collision head attention-pools the pre-action frame,
concatenates it with the action embedding, and applies LayerNorm
and a $512\rightarrow256\rightarrow1$ network with GELU.
The goal image enters the distance head.

\subsection{Supervision and Losses}
\label{sec:supp_losses}

Let $z_{t+j}$ denote an encoded real frame and $\hat z_{t+j}$
its autoregressive prediction.
Visual prediction uses
\begin{equation}
    \mathcal L_{\mathrm{visual}}
    =
    \frac{1}{KND}
    \sum_{j=1}^{K}
    \left\|
        \hat z_{t+j}
        -
        \operatorname{sg}(z_{t+j})
    \right\|_F^2,
\end{equation}
averaged over the minibatch, where $\operatorname{sg}$ stops
gradients through the target.

\paragraph{Distance targets.}
Each training window uses its original goal and three goals
sampled without replacement from an eight-goal auxiliary pool
in the same scene.
For goal $g$, the target is the simulator geodesic distance
$d_j(g)$ at the corresponding real state.
We standardize it as
$\bar d_j(g)=(d_j(g)-\mu_d)/\sigma_d$,
with training statistics $\mu_d=7.048477$\,m and
$\sigma_d=5.107894$\,m.
Let $w_j$ be the latest eight real frames ending at $t+j$,
and let $\hat w_j$ be the latest eight frames from the initial
real history followed by the first $j$ imagined frames.
Writing $\bar D$ for the normalized head output and $\ell$
for Smooth L1 with transition parameter one, we use
\begin{align}
    L_d^{\mathrm{real}}
    &=
    \operatorname{mean}_{g,\,j=0:K}
    \ell\bigl(
        \bar D(w_j,z_g),
        \bar d_j(g)
    \bigr),
    \\
    L_d^{\mathrm{AR}}
    &=
    \operatorname{mean}_{g,\,j=1:K}
    \ell\bigl(
        \bar D(\hat w_j,z_g),
        \bar d_j(g)
    \bigr).
\end{align}
All means also include the batch dimension.
Planning converts the output to meters and clamps negative
estimates to zero.

\paragraph{Blocked-motion targets.}
For a forward command, a transition is labeled blocked when the
realized horizontal endpoint differs from the intended
collision-free endpoint by more than $0.05$\,m.
This includes motions altered by contact and sliding.
Collision loss is binary cross-entropy with positive-class
weight 20, averaged over forward actions.
We supervise both real pre-action latents and the pre-action
latents encountered during autoregressive rollout, yielding
$L_c^{\mathrm{real}}$ and $L_c^{\mathrm{AR}}$.
The sigmoid outputs are used as blocked-motion risk scores.
Planning sums these risk scores over forward actions.

\paragraph{Candidate supervision.}
Additional simulator labels cover legal eight-action branches
from 32 training states per scene, for 2,304 states across
72 scenes.
Every fourth auxiliary-training update samples four states
and 16 distinct sequences per state.
Sequence sampling uses action prior $(0.65,0.175,0.175)$
for forward, left, and right, subject to the constraints in
Supplement~\ref{sec:supp_planning}.
Each branch supplies terminal geodesic distance and per-action
blocked labels.
The corresponding losses $L_d^{\mathrm{cand}}$ and
$L_c^{\mathrm{cand}}$ use the same normalized regression
and masked classification objectives.
We recompute encodings and imagined rollouts from real initial
observations at each update.

After warmup, the distance and collision objectives in
Eq.~\ref{eq:joint_objective} are
\begin{align}
    \mathcal L_{\mathrm{distance}}
    &=
    L_d^{\mathrm{real}}
    +0.5L_d^{\mathrm{AR}}
    +0.5I_{\mathrm{cand}}L_d^{\mathrm{cand}},
    \\
    \mathcal L_{\mathrm{collision}}
    &=
    L_c^{\mathrm{real}}
    +0.5L_c^{\mathrm{AR}}
    +I_{\mathrm{cand}}L_c^{\mathrm{cand}},
\end{align}
where $I_{\mathrm{cand}}$ indicates an update with candidate
supervision.
The outer weights are $\lambda_d=1$ and $\lambda_c=0.25$.
Distance disables collision supervision and its planning term.
L2 uses the visual prediction objective alone.
The three indoor variants use neither SIGReg nor a ranking loss.

\subsection{Training Schedule}
\label{sec:supp_training}

The main-paper indoor variants use seed 3072, batch size 64,
and 109,036 optimizer updates, corresponding to two passes
over 3,489,172 training windows.
The first pass trains visual dynamics, using rollout lengths
one, four, and eight over the first 15\%, next 20\%,
and remaining 65\% of that pass.
The second pass uses eight-step rollouts and enables the
active task heads.
During its first 1,000 updates, task-head inputs are detached
from the latent model and the auxiliary weight increases
linearly to one.
The ordinary autoregressive distance term is enabled after
this warmup.
The remaining task losses operate on detached inputs during
warmup.
Subsequently, task gradients update the projection and dynamics
together with the heads.
The detached D+C control keeps task-head inputs detached throughout
training, so task losses update only the heads while visual prediction
trains the shared model. All other training and planning settings
match D+C.

Optimization uses AdamW with peak learning rate $10^{-4}$,
weight decay $10^{-3}$, gradient norm clipping at one,
and bfloat16 mixed precision.
The projection and dynamics use a 3\% learning-rate warmup
followed by cosine decay to 10\% of the peak rate.
Active heads use a separate 1,000-update warmup and cosine
decay over the second pass.
Candidate batches accumulate gradients over two microbatches
of two states before the optimizer update.
Evaluation uses the final checkpoint of each independently
trained variant.

\subsection{Planning}
\label{sec:supp_planning}

The indoor planner uses two CEM iterations, 256 candidates
per iteration, 16 elites, and an eight-action horizon.
Each decision initializes every horizon position with
probabilities $(0.65,0.175,0.175)$ for forward, left, and right.
The updated distribution is $0.1$ times the previous
distribution plus $0.9$ times the empirical elite distribution.
The planner retains the lowest-cost sequence across iterations
and executes its first action.
Stable sorting preserves sampling order for tied costs,
and a later candidate replaces the retained best only if
its cost is strictly lower.

Candidate generation permits at most three consecutive turns
in the same direction.
A turn in the opposite direction requires an intervening
forward action.
These constraints include the executed action history and
are shared by L2, Distance, and Distance+Collision.
All three variants use the same CEM parameters.

\paragraph{Planning latency.}
On one NVIDIA L40S, median decision latency is 298\,ms for L2,
310\,ms for Distance, and 316\,ms for D+C. All use one environment,
two CEM iterations, 256 candidates, and an eight-step horizon.
We time three repetitions at one state per benchmark scene after five
warmup decisions, with CUDA synchronization. Timing includes image
preprocessing and encoding, candidate sampling, rollouts, cost evaluation,
and action selection; rendering, model loading, and disk access are excluded.

\subsection{Planning Objectives with Fixed Model Weights}
\label{sec:supp_fixed_costs}

The control in Table~\ref{tab:fixed_model_costs} uses the final jointly
trained Distance+Collision checkpoint at update 109,036 for all four
objectives.
The encoder, projection, dynamics, and task heads are fixed.
All runs use the same 200 benchmark episodes, stored goal images,
eight-action horizon, CEM settings, action constraints, 120-action budget,
and evaluation seed 3072.
Each objective controls its own closed-loop trajectory and CEM search.
The shared-candidate diagnostic in Supplement~\ref{sec:supp_candidates}
separately evaluates identical candidate pools at common states.

The Distance control in Table~\ref{tab:distance_train_plan} applies
L2 and distance scoring to the final Distance-trained checkpoint,
with the same episode set, evaluation seed, and planning settings.
Section~\ref{sec:fixed_rollout_ranking} additionally fixes the candidate
sequences and predicted rollouts to compare their scoring at common states.

Write $L(\mathbf a)=J_{\mathrm{L2}}(\mathbf a)$ for terminal latent
mean squared error, $D(\mathbf a)=\hat d_{t+K}$ for predicted distance
in meters, and
\begin{equation}
    C(\mathbf a)=\sum_{k=1}^{K}
    \mathbf{1}[a_{t+k-1}=\mathrm{forward}]\hat p_{t+k}
\end{equation}
for accumulated blocked-motion risk.
The four costs are
\begin{align}
    J_{\mathrm{L2}}(\mathbf a) &= L(\mathbf a), \\
    J_{\mathrm{Distance}}(\mathbf a) &= D(\mathbf a), \\
    J_{\mathrm{L2+C}}(\mathbf a) &= \alpha L(\mathbf a)+0.5C(\mathbf a), \\
    J_{\mathrm{Distance+C}}(\mathbf a) &= D(\mathbf a)+0.5C(\mathbf a).
\end{align}

\paragraph{Validation-based scale matching.}
We set $\alpha$ from validation candidate scores to match the variation
of latent distance to that of predicted geodesic distance.
We sample one validation trajectory from each of the 72 training scenes
and take two history windows per trajectory, yielding 144 states.
The source tasks are checked against the evaluation benchmark for overlap.
Each state supplies 64 legal eight-action candidates drawn with the
prior and turn constraints in Supplement~\ref{sec:supp_planning}.
For state $s$, let $q_s^D$ and $q_s^L$ denote the interquartile ranges
of $D$ and $L$ over its candidates.
We retain states with $q_s^D>0.01$\,m and $q_s^L>10^{-6}$ and use
\begin{equation}
    \alpha=\operatorname{median}_{s}\frac{q_s^D}{q_s^L}
    =8.9042349169.
\end{equation}
All 144 states meet these thresholds.
The implementation minimizes the equivalent cost
$L+(0.5/\alpha)C$, with $0.5/\alpha=0.0561530558$.
The scale is fixed before benchmark evaluation, without a success-rate sweep.

\paragraph{Relation to the training comparison.}
These runs change the planning objective of one jointly trained model.
The three main configurations in Table~\ref{tab:components} each have
their own training objective and final checkpoint.
Consequently, Distance-only planning on the fixed Distance+Collision
checkpoint gives 57.0\% success, while the independently trained Distance
configuration gives 62.5\%.
Together, the two comparisons describe the effects of the cost used
at inference and the model learned under its associated supervision.

\section{Indoor Data and Evaluation}
\label{sec:supp_data}

\subsection{Training Data and Goals}

The training corpus contains 500 trajectories in each of
72 Gibson training scenes.
For each scene, 450 trajectories are used for training
and 50 for validation, giving 32,400 and 3,600 trajectories
respectively.
Collection combines frontier exploration for up to 80 actions
with shortest-path-guided recovery toward the goal.
Recovery begins earlier if the agent comes within two meters
of the goal.
The simulator provides trajectory geometry and training labels.

RGB observations are rendered at $320\times240$, with a
$90^\circ$ horizontal field of view and sensor height 1.25\,m.
The model receives resized RGB images.
Forward motion is 0.25\,m and turns are $30^\circ$.
The simulator permits navmesh sliding.

Goal positions come from the Gibson ImageNav annotations.
At each goal position, twelve uniformly spaced headings are
screened using image detail and depth-based view quality.
A deterministic selection among the three highest-quality
eligible views provides the stored $224\times224$ goal image.
The quality filter removes near-uniform, highly dark or bright,
and low-detail close-wall views.
Depth is used during this dataset preparation step.
Navigation inputs are RGB history, action history,
and the goal image.

\subsection{Benchmark Construction}

The fixed benchmark contains 100 episodes from 20 training
scenes and 100 episodes from 14 held-out scenes.
Each seen scene contributes five episodes;
held-out scenes contribute seven or eight.
Each split contains 34 easy, 33 medium, and 33 hard episodes.
Difficulty labels are inherited from the source ImageNav
annotations.
Episode sampling uses seed 3072.
Seen-scene evaluation uses new source tasks, with exclusions
checked against the training episodes and their start and
goal poses.
All methods use identical benchmark starts and stored
goal images.

\subsection{Metrics and Control Interfaces}
\label{sec:supp_evaluation}

For episode $i$, arrival success $S_i$ is one if geodesic
goal distance reaches at most one meter before the method's
evaluation budget or native termination.
Let $d_i^0$ be the initial geodesic distance and $p_i$ the
realized horizontal path length up to first arrival.
Then
\begin{equation}
    \mathrm{SPL}
    =
    \frac{1}{n}
    \sum_{i=1}^{n}
    S_i
    \frac{d_i^0}{\max(d_i^0,p_i)}.
\end{equation}
Failed episodes contribute zero.
Turns consume action budget but add no translational path
length.
The blocked-action rate pools blocked transitions across
episodes and divides by the total number of executed actions.
For the paired closed-loop SR improvement, we resample scenes with
replacement, retaining all episodes and paired model outcomes within
each sampled scene, and report the 2.5th and 97.5th percentiles.
This interval measures variation across evaluation scenes with
the training seed fixed.

Our three variants, DINO-WM, LeWorldModel, and NWM
use at most 120 discrete actions.
ViNT and NoMaD use their native proportional controllers
at 4\,Hz for at most 600 updates, with maximum linear speed
$0.2$\,m/s and angular speed $0.4$\,rad/s.
Both budgets permit at most 30\,m of forward travel.
RFSG uses its native discrete actions and STOP decision;
reported metrics use the first 120 decisions and terminate
earlier if the policy stops.
Arrival is recorded independently of whether a method
predicts STOP.

\section{External Baseline Implementations}
\label{sec:supp_baselines}

\paragraph{DINO-WM.}
We train DINO-WM on the same navigation corpus using its
frozen DINOv2-S/14 patch representation.
It uses three observations of history, a six-layer predictor,
and an eight-action planning horizon.
Training uses 67,500 updates, batch size 64,
and AdamW with learning rate $5\times10^{-4}$
and weight decay $0.01$.
Evaluation uses the terminal latent
mean squared error, with 256 CEM samples, 16 elites,
and two iterations.

\paragraph{LeWorldModel.}
Our navigation adaptation trains a ViT-Tiny encoder from
scratch and uses eight observations and eight predicted actions.
The training run uses batch size 224 and 124,608 updates,
approximately eight passes over the navigation windows.
Planning uses terminal latent mean squared error and the
same discrete CEM budget as our model.

\paragraph{ViNT and NoMaD.}
Both policies use released checkpoints without adaptation
to our corpus.
ViNT receives six context images resized to $85\times64$.
NoMaD receives four images resized to $96\times96$ and uses
goal-conditioned inference with ten diffusion steps.
NoMaD samples eight waypoint trajectories and executes the
first sample through the native controller.
Both controllers track the third predicted waypoint and
receive the final goal image directly.
The continuous control budgets are specified in
Supplement~\ref{sec:supp_evaluation}.

\paragraph{RFSG.}
We use the released image-goal checkpoint without adaptation.
Its native policy combines $128\times128$ RGB input,
recurrent state, object detections, and an episodic graph
with up to 16 nodes.
The graph and recurrent state are reset for each episode.
Actions are sampled from its categorical distribution over
STOP, forward, left, and right.
Motion uses the same 0.25\,m translation and $30^\circ$
turns as our discrete environment.

\paragraph{NWM.}
The eight-step evaluation uses the released CDiT-XL/2
checkpoint at 100,000 updates, with four context observations
and 50 DDIM steps per prediction.
Decoded RGB predictions are fed back autoregressively.
Terminal LPIPS-Alex scores guide categorical CEM with
32 candidates, four elites, and two iterations.
The planner executes one discrete action before replanning
and uses a 120-action budget.

\paragraph{RAE-NWM.}
For RAE-NWM~\cite{zhang2026rae}, we use the released B-size EMA checkpoint with four
observations and an eight-step horizon.
The native curve-based CEM samples 120 trajectories,
retains three elites, and executes their mean trajectory
after one iteration.
Prediction uses 50 shifted Euler transport steps,
and the cost is terminal normalized DINO patch cosine distance.
The controller replans every three updates and uses up to
300 updates at 3\,Hz, with maximum linear speed
$0.3$\,m/s and angular speed $0.3$\,rad/s.
This permits at most 30\,m of forward travel.
Past commanded velocities provide the odometry input.

\section{FourRooms Protocol}
\label{sec:supp_toy}

\subsection{Layouts, Observations, and Collection}

Each $19\times19$ layout has outer walls and two crossing
interior walls.
Four door positions independently take one of eight locations
along their wall segments, producing 4,096 possible layouts.
We assign 512 layouts to training, 64 to validation,
and 64 to testing without overlap.
Each room contains two sparse colored landmarks.
Their appearance is randomized independently of layout
geometry and task goals.

Images use a fixed global canvas, with only a $7\times7$
neighborhood around the agent revealed according to
wall-based line of sight.
The agent's location and heading are rendered within
the visible neighborhood.
Unobserved cells have a constant background and remain
hidden until observed again.
The goal image follows the same rendering procedure.
This rendering hides unobserved walls and passages while retaining
localization on the canvas.
The five-frame input history supplies recent observations;
observations are not accumulated into a persistent map.

For each training layout, we collect 16 trajectories of
128 transitions, giving 1,048,576 transitions.
The collection policy follows randomly selected waypoints
with 25\% random actions.
Waypoint sampling favors another room with probability 0.7.
The first four trajectories contain short prefixes that
traverse each doorway in both directions.
Goal relabeling balances nearby goals, farther goals in
the same room, and goals in another room.
Goal headings are sampled independently.

\subsection{Models and Training}

Both models use a ViT-Tiny encoder trained from scratch,
width 192, 12 layers, three heads, patch size 14,
and $224\times224$ inputs.
Patch features are pooled to $4\times4$ spatial tokens.
The dynamics predictor has four blocks, four attention heads,
and feed-forward width 768.
Both models use history length five and rollout horizon five.
The Distance head receives the five observed frames and
the available predicted prefix, with padding masked for
shorter prefixes.
At the terminal prediction it reads ten frames.

Both models minimize latent prediction error with detached
future targets and SIGReg weighted by 0.09, using
1,024 random projections.
The Distance model additionally regresses shortest remaining
action count divided by 32, with Smooth L1 weights one
for real inputs and 0.5 for imagined inputs.
Action distance includes turns and is minimized over terminal
heading at the goal cell.
Distance supervision begins after 10,000 updates and
increases linearly over the next 1,000.

Training uses seed 3072, 50,000 updates, batch size 64,
AdamW with learning rate $10^{-4}$ and weight decay $10^{-3}$,
gradient norm clipping at one, and bfloat16 precision.
The learning rate warms up for 1,000 updates and then follows
cosine decay to 10\% of its peak.
Each minibatch samples one training layout uniformly and
draws its 64 windows within that layout.
Both methods use the same initialization seed and their
final checkpoints.

\subsection{Evaluation}

Each of 64 held-out layouts supplies two same-room and
six cross-room episodes, for 512 paired episodes.
Initial shortest cell distances are sampled from 6 to 14
for same-room tasks and 12 to 30 for cross-room tasks.
Each case provides a five-frame real history.
At every decision, the planner evaluates all 243 action
sequences of length five and executes the first action.
Exactly tied costs are resolved uniformly using a shared
case-and-step seed.
Episodes allow 96 actions and succeed on reaching the
goal cell at any heading.

Action SPL is $S\ell^*/\max(\ell^*,n_a)$, where $\ell^*$
is the shortest action distance from the initial state
and $n_a$ counts executed actions, including turns and
blocked forward attempts.
Candidate diagnostics use the shared initial histories
and exhaustive candidate pools.
Endpoint regret is measured in remaining action count.
Pairwise ranking excludes equal ground-truth distances
and gives half credit to tied predicted scores.
Paired confidence intervals resample layouts with
5,000 bootstrap replicates.

Table~\ref{tab:fourrooms} reports navigation and candidate-ranking metrics for the paired test tasks.
Figure~\ref{fig:fourrooms_outcomes} in the main paper plots the same-room
and cross-room success rates and room-transition frequency.
On the 384 cross-room tasks, the fraction of episodes entering another
room is 5.7\% for L2 and 47.9\% for Distance.

\begin{table}[t]
    \centering
    \small
    \setlength{\tabcolsep}{4pt}
    \begin{tabular}{lrr}
        \toprule
        Metric & L2 & Distance \\
        \midrule
        Overall SR (\%) $\uparrow$ & 13.7 & 33.4 \\
        Same-room SR (\%) $\uparrow$ & 48.4 & 50.8 \\
        Cross-room SR (\%) $\uparrow$ & 2.1 & 27.6 \\
        Action SPL $\uparrow$ & 0.101 & 0.219 \\
        \midrule
        Endpoint regret (actions) $\downarrow$ & 4.381 & 2.621 \\
        Pairwise ranking (\%) $\uparrow$ & 49.6 & 65.6 \\
        \bottomrule
    \end{tabular}
    \caption{
        Partial FourRooms results on 512 paired episodes.
        Action SPL uses shortest action distance and executed action count, including turns.
        Ranking metrics use common candidate sets at the initial states.
    }
    \label{tab:fourrooms}
\end{table}

\subsection{Results by Initial Action Distance}
\label{sec:supp_toy_distance}

Same-room and cross-room tasks have different initial-distance
distributions under the sampling protocol above.
Table~\ref{tab:fourrooms_distance_strata} therefore groups the existing
512 paired episodes by their initial shortest action distance, including
turns, as well as by room relation.
Each row evaluates both models on the same episodes.

In the shared 12--15-action bin, Distance improves success from 11.1\%
to 33.3\% for same-room tasks and from 2.6\% to 41.0\% for cross-room tasks.
Distance also improves success in both longer cross-room bins.
The table reports all distance strata and their sample counts.

\begin{table}[t]
    \centering
    \small
    \setlength{\tabcolsep}{4pt}
    \begin{tabular}{llrrr}
        \toprule
        Task & Actions & Count & L2 & Distance \\
        \midrule
        Same-room & 0--7 & 17 & 70.6 & 47.1 \\
        Same-room & 8--11 & 83 & 56.6 & 57.8 \\
        Same-room & 12--15 & 27 & 11.1 & 33.3 \\
        Same-room & 16--19 & 1 & 0.0 & 0.0 \\
        \midrule
        Cross-room & 12--15 & 39 & 2.6 & 41.0 \\
        Cross-room & 16--19 & 120 & 5.8 & 38.3 \\
        Cross-room & 20+ & 225 & 0.0 & 19.6 \\
        \bottomrule
    \end{tabular}
    \caption{FourRooms success rates (\%) by initial shortest action
    distance and room relation. Counts sum to 128 same-room and 384
    cross-room episodes. These are descriptive strata of the existing
    evaluation set.}
    \label{tab:fourrooms_distance_strata}
\end{table}

\section{Shared-State Diagnostics}
\label{sec:supp_candidates}

\subsection{State and Candidate Selection}

We sample states from the saved trajectories of L2, Distance,
and Distance+Collision on all 200 benchmark episodes.
Eligible states occur every four actions after an eight-frame
history is available, have remaining goal distance above
three meters, and have less than 0.5\,m height variation
within the history.
Selection balances source models and scenes, producing
six states per scene and 204 states in total.
Within each source model, selection prioritizes one connector
state and one state sharing the goal's region, with
deterministic fallback when a category is unavailable.
Selection uses geometry and trajectory availability.

Each state has 256 distinct legal eight-action sequences.
Sampling balances feasible first actions and uses prior
$(0.65,0.175,0.175)$ for subsequent actions, with the turn
constraints in Supplement~\ref{sec:supp_planning}.
The same real history, goal image, and candidate list
are supplied to every model.
Models use their own encoders, dynamics, and scoring functions.
Simulator branches provide the endpoint geodesic distances
and blocked-motion labels used for analysis.
Candidate scores are computed from imagined latent rollouts.
For the fixed-rollout comparison in Sec.~\ref{sec:fixed_rollout_ranking},
both scoring rules use the Distance model's encoder, dynamics, and
identical predicted rollouts; only the scoring rule changes.

\subsection{Metrics and Aggregation}

For a candidate pool $\mathcal{A}$, let
$\mathbf{a}^{*}_{m}$ be the sequence selected by model $m$.
Its endpoint regret is
\begin{equation}
    R_m
    =
    d_{\mathrm{geo}}
    \left(
        s_K(\mathbf{a}^{*}_{m}),g
    \right)
    -
    \min_{\mathbf{a}\in\mathcal{A}}
    d_{\mathrm{geo}}
    \left(
        s_K(\mathbf{a}),g
    \right).
    \label{eq:endpoint_regret}
\end{equation}
Pairwise accuracy compares all pairs with absolute true
endpoint-distance difference of at least 0.1\,m.
Correct ordering receives credit one, reversed ordering zero,
and an exact predicted-score tie one half.
Selection uses the first minimum in the fixed candidate
order for tied scores.
The collision-free diagnostic retains candidates with
no blocked forward action and evaluates the 172 states
with nonempty filtered pools.
Of these, 165 states have at least one pair meeting the 0.1\,m
distance-gap criterion and contribute to collision-free ranking accuracy.
The simulator-based filter is used for this diagnostic; online planning
uses the learned costs and the action constraints.

We average diagnostic metrics over states.
Paired confidence intervals resample the 34 scenes,
retaining all states and model outcomes from each sampled
scene, with 4,000 bootstrap replicates and seed 3072.

\subsection{Candidate Selection}

Table~\ref{tab:candidate_analysis} reports full-pool results for the shared-state
diagnostic in Sec.~\ref{sec:candidate_analysis}.

\begin{table}[t]
    \centering
    \small
    \setlength{\tabcolsep}{4pt}
    \begin{tabular}{lrrr}
        \toprule
        Model & Regret & Ranking & Blocked \\
        \midrule
        L2 & 0.938 & 57.3 & 2.064 \\
        Distance & 0.676 & 66.9 & 1.892 \\
        Distance+Collision & 0.558 & 65.9 & 1.206 \\
        \bottomrule
    \end{tabular}
    \caption{
        Shared-candidate analysis over 204 states.
        Regret is measured in meters, ranking accuracy in percent, and blocked motion as the mean number of blocked forward actions in the selected eight-step sequence.
    }
    \label{tab:candidate_analysis}
\end{table}

\paragraph{Collision-free candidates.}
Table~\ref{tab:candidate_collision_free} reports candidate evaluation
after removing sequences with blocked forward motion.
Distance reduces endpoint regret from 0.808 to 0.474\,m and improves
pairwise progress accuracy from 55.2\% to 71.7\%.
This analysis measures progress evaluation among simulator-feasible
candidate sequences from the same partial observation histories.

\begin{table}[t]
    \centering
    \small
    \setlength{\tabcolsep}{5pt}
    \begin{tabular}{lrr}
        \toprule
        Model & Regret (m) & Ranking (\%) \\
        \midrule
        L2 & 0.808 & 55.2 \\
        Distance & 0.474 & 71.7 \\
        Distance+Collision & 0.440 & 69.1 \\
        \bottomrule
    \end{tabular}
    \caption{Collision-free shared-candidate analysis. Regret averages
    172 states with nonempty filtered pools; ranking averages 165 states
    with qualifying candidate pairs. Each model uses its usual planning cost.}
    \label{tab:candidate_collision_free}
\end{table}

\subsection{Regions and Connectors}
\label{sec:supp_regions}

We rasterize navigable space at 0.05\,m resolution and
compute clearance from obstacles.
Connected components with clearance at least 0.45\,m
and area at least $0.5$\,m$^2$ form region cores.
Multi-source shortest-path growth assigns surrounding
free space to these cores.
Regions smaller than $3$\,m$^2$ are removed and the
remaining cores are grown again.
These labels describe geometric regions of navigable space,
defined by clearance and connectivity rather than semantic room categories.
The simulator geometry and region labels are used for post-hoc analysis;
the navigation model receives RGB history, previous actions, and a goal image.

A connector state has a goal in another region and lies
within two meters of a region boundary along the shortest
path to that goal.
The shared-state set contains 59 such states.
A trajectory transition requires persistence in the new
region for at least two samples within the next six
observations, with an endpoint exception for a terminal entry.
Full-trajectory region analysis uses the 187 episodes whose
three compared trajectories remain within a 0.5\,m
height range.
The remaining 13 episodes remain included in navigation
and blocked-motion statistics.

\paragraph{Region entry at matched budgets.}
Among the 187 single-floor episodes, 55 have different start and goal regions.
For the L2 and Distance comparison, each pair is truncated to the shorter
of its two executed action sequences.
We count episodes that enter a previously unvisited geometric region,
and episodes that enter the region containing the goal.
The respective counts are 21 and 16 for L2, and 33 and 30 for Distance.

\section{Qualitative Examples}
\label{sec:supp_qualitative}

\begin{figure*}[p]
    \centering
    \includegraphics[width=\textwidth]{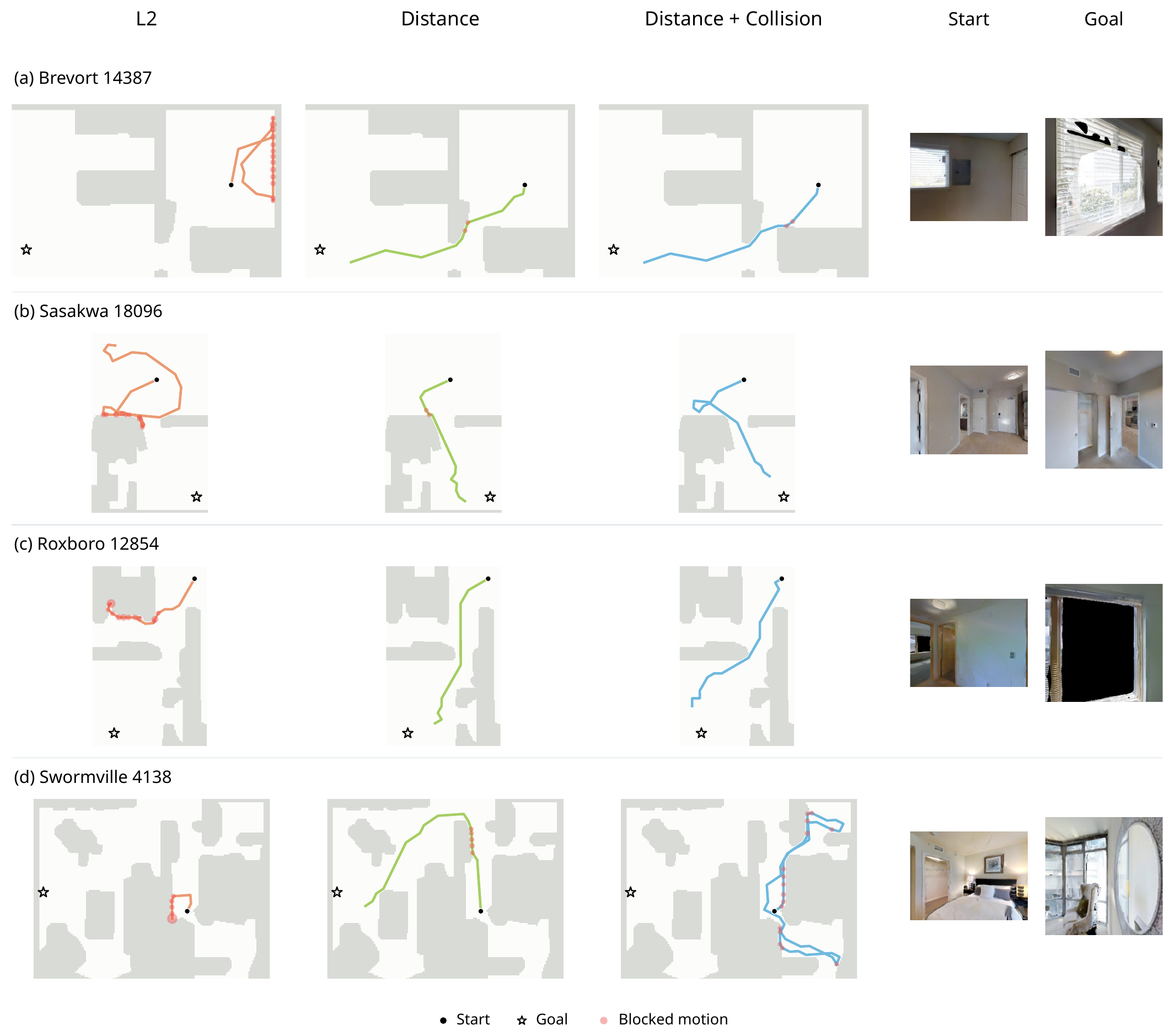}
    \caption{Paired trajectories in Brevort, Sasakwa, Roxboro, and Swormville.
    Each row shares the start, goal, and map extent across the three models.
    Red markers indicate blocked motion.}
    \label{fig:supp_trajectories_1}
\end{figure*}

\begin{figure*}[p]
    \centering
    \includegraphics[width=\textwidth]{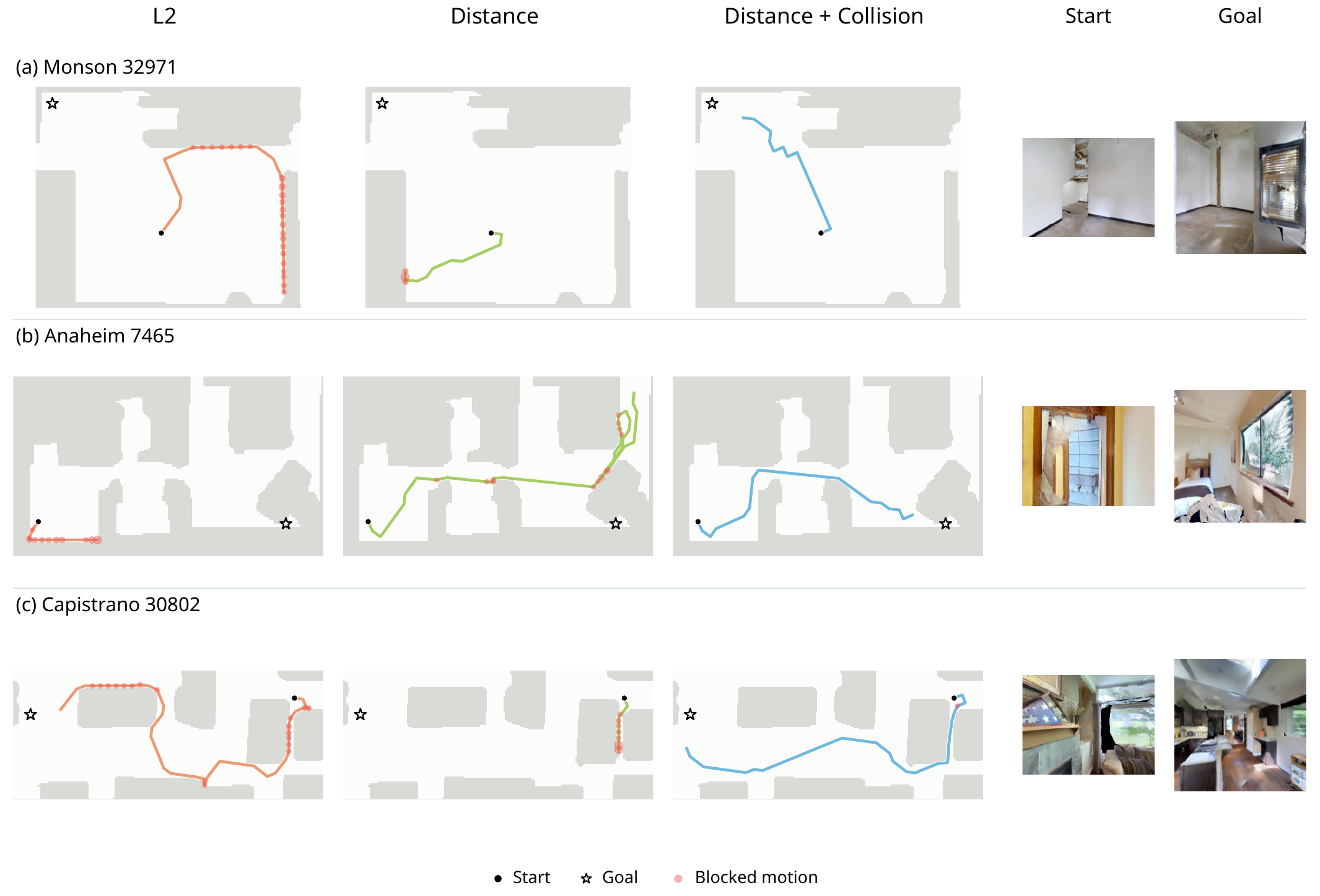}
    \caption{Paired trajectories in Monson, Anaheim, and Capistrano.
    Each row shares the start, goal, and map extent across the three models.
    Red markers indicate blocked motion.}
    \label{fig:supp_trajectories_2}
\end{figure*}

Figures~\ref{fig:supp_trajectories_1} and~\ref{fig:supp_trajectories_2}
show seven additional paired episodes in our trajectory gallery.
Each row compares L2, Distance, and Distance+Collision at the same
start and goal, with identical map crops and scales across models.
The shared starting observation is rendered from the saved evaluation
pose and camera configuration; the goal image comes from the benchmark goal bank.
Circles mark starts, stars mark goals, and red markers indicate blocked motion.
Maps are used for visualization.

The gallery includes cross-space progress, blocked motion, and contrasting
outcomes across the three models.
Aggregate comparisons use the complete evaluation sets specified above.

\clearpage
\begingroup
\setlength{\intextsep}{8pt plus 2pt minus 2pt}
\setlength{\textfloatsep}{12pt plus 2pt minus 2pt}
\section{Additional Quantitative Evidence}
\label{sec:supp_additional}

The following experiments extend the main paper's analysis of learning
and planning with explicit navigation costs. They retain the original
benchmark, inputs, and evaluation protocol.

\subsection{Paired Training Seeds}
\label{sec:supp_seed_robustness}

We repeat L2, Distance, and D+C with two additional training seeds, using the unchanged training and planning settings.
Each run completes 109,036 updates and is evaluated using its final
checkpoint. All nine runs share the original 200 episodes and evaluation
seed. Table~\ref{tab:supp_seeds} includes the original seed
reported in the main paper and both additional seeds.
Distance outperforms L2, and D+C outperforms Distance, for every paired
seed in both overall and unseen-scene SR.

\begin{table}[!ht]
    \centering
    \small
    \setlength{\tabcolsep}{5pt}
    \begin{tabular}{lrrr}
        \toprule
        & \multicolumn{3}{c}{Overall SR (\%) by training seed} \\
        \cmidrule(lr){2-4}
        Model & seed1 & seed2 & seed3 \\
        \midrule
        L2 & 40.5 & 38.5 & 36.5 \\
        Distance & 62.5 & 62.5 & 61.0 \\
        D+C & 71.0 & 69.0 & 64.5 \\
        \bottomrule
    \end{tabular}
    \par\vspace{5pt}
    \begin{tabular}{lrrr}
        \toprule
        & \multicolumn{3}{c}{Mean $\pm$ sample standard deviation} \\
        \cmidrule(lr){2-4}
        Model & SR (\%) & Unseen SR (\%) & SPL \\
        \midrule
        L2 & $38.5\pm2.0$ & $37.0\pm2.6$ & $0.307\pm0.012$ \\
        Distance & $62.0\pm0.9$ & $55.0\pm2.6$ & $0.521\pm0.007$ \\
        D+C & $68.2\pm3.3$ & $62.0\pm4.0$ & $0.541\pm0.017$ \\
        \bottomrule
    \end{tabular}
    \caption{Paired training-seed replication. Each model is trained
    independently with each listed seed. All evaluations use the same
    100 seen-scene and 100 unseen-scene episodes. Standard deviations
    describe variation across the three training runs. SR and SPL
    aggregate all 200 episodes unless marked unseen.}
    \label{tab:supp_seeds}
\end{table}

\paragraph{Paired scene uncertainty.}
For the main-paper seed, adding collision to Distance improves overall
SR by 8.5 points, with a 95\% interval of $[1.5,15.4]$.
On hard tasks the gain is 22.7 points, with interval $[10.2,35.0]$.
The unseen-scene gain is 4.0 points, with interval $[-5.9,12.1]$.
These intervals use 10,000 paired scene-bootstrap replicates, stratified
by the seen and unseen splits when both are present.
They describe evaluation-scene variation at a fixed training seed;
the standard deviations in Table~\ref{tab:supp_seeds} describe training-seed
variation on the fixed benchmark.

\subsection{Forward-Motion Feasibility and Cost Weight}
\label{sec:supp_motion_rates}

To complement the main paper's blocked-action rate, we divide the number
of blocked forward actions by the number of executed forward actions.
We also report turns as a fraction of all executed actions.
Both ratios pool action counts across the complete benchmark.
Distance to D+C reduces the forward-conditioned blocked rate from
55.9\% to 30.2\%, alongside turn frequencies of 36.7\% and 41.2\%
(Table~\ref{tab:supp_motion_rates}).

\begin{table}[!ht]
    \centering
    \small
    \setlength{\tabcolsep}{5pt}
    \begin{tabular}{lrrrr}
        \toprule
        Checkpoint & $\beta$ & SR & Blocked / fwd. & Turns / all \\
        \midrule
        Distance & 0 & 62.5 & 55.9 & 36.7 \\
        \midrule
        D+C & 0 & 57.0 & 56.3 & 36.4 \\
        D+C & 0.25 & 64.5 & 41.0 & 40.0 \\
        D+C & 0.5 & 71.0 & 30.2 & 41.2 \\
        D+C & 1.0 & 70.0 & 24.6 & 42.8 \\
        \bottomrule
    \end{tabular}
    \caption{Forward-motion feasibility and collision-weight sensitivity.
    Rates are percentages on 200 episodes. The lower block keeps the
    D+C checkpoint fixed and varies only $\beta$ in Eq.~\ref{eq:planning_cost}.
    The first row uses the independently trained Distance checkpoint.}
    \label{tab:supp_motion_rates}
\end{table}

On the fixed D+C checkpoint, positive collision weights improve SR
and reduce blocked forward motion relative to $\beta=0$. SR is similar
at 0.5 and 1.0; the main-paper setting remains $\beta=0.5$.

\subsection{Additional Branch Supervision}
\label{sec:supp_branch_ablation}

We train a matched Distance control that removes the candidate-branch
loss while retaining geodesic supervision on real and autoregressive
windows from recorded trajectories. Initialization seed, training windows,
optimizer schedule, final update, architecture, and planner match Distance.
Table~\ref{tab:supp_branch_ablation} shows that distance supervision
improves SR from 40.5\% to 54.5\% using only geodesic labels at recorded
trajectory states. Additional branch supervision raises SR to 62.5\%.

\begin{table}[!ht]
    \centering
    \small
    \setlength{\tabcolsep}{5pt}
    \begin{tabular}{lrrr}
        \toprule
        Configuration & SR (\%) & Unseen SR (\%) & SPL \\
        \midrule
        L2 & 40.5 & 38.0 & 0.310 \\
        Distance, recorded only & 54.5 & 44.0 & 0.446 \\
        Distance, with branches & 62.5 & 58.0 & 0.515 \\
        \bottomrule
    \end{tabular}
    \caption{Contribution of candidate-branch supervision. All runs use
    seed 3072 and the same 200-episode benchmark. Both Distance variants
    use simulator geodesic labels; the middle row obtains them only at
    states from the recorded trajectories.}
    \label{tab:supp_branch_ablation}
\end{table}

\paragraph{Additional supervision.}
The training branch bank contains 2,350,836 legal eight-action sequences
from 2,304 existing training states. Each sequence stores one terminal
geodesic distance and eight blocked-motion labels, totaling 28.2\,MB
of label arrays. Labels are generated offline using training-scene
navigation meshes and reused during optimization. Branches add no RGB
frames to visual-prediction training. Distance and D+C use these labels
for their active task heads; L2 and the external visual-prediction
baselines do not use them. The sampling schedule is specified in
Supplement~\ref{sec:supp_losses}.

\clearpage
\endgroup

\end{document}